\pdfoutput=1
\documentclass[11pt]{article}
\usepackage[T1]{fontenc}
\usepackage[utf8]{inputenc}
\usepackage[margin=1in]{geometry}
\usepackage{microtype}
\usepackage{amsmath}
\usepackage{newtxtext}
\usepackage{newtxmath}

\usepackage{graphicx}
\usepackage{booktabs}
\usepackage{array}
\usepackage{caption}
\usepackage{enumitem}
\usepackage[hyphens]{url}
\usepackage[hidelinks]{hyperref}

\newcommand{\bw}{BW-$\delta$Sync}
\newcommand{\bwt}{BW-$\delta$Sync+$T_{\max}$}
\newcommand{\scn}[1]{\textit{#1}}
\newcommand{\act}[1]{\textsc{#1}}
\newcommand{\Qeff}{Q_{\mathrm{eff}}}

\hypersetup{
  pdftitle={When Does Scheduling Help? Rules, Fixed Periods and a Learning Agent for Delta-CRDT Synchronization on Battery-Constrained Replicas},
  pdfauthor={Y. Santhosh Ashish, Ireddi Rakshitha, Yashwanth Devavarapu},
  pdfkeywords={CRDT, delta-state replication, mobile synchronization, energy, online learning, autonomous agents, simulation}
}

\title{When Does Scheduling Help?\\ Rules, Fixed Periods and a Learning Agent for\\ Delta-CRDT Synchronization on Battery-Constrained Replicas}
\author{Y. Santhosh Ashish\textsuperscript{1}, Ireddi Rakshitha\textsuperscript{2}, and Yashwanth Devavarapu\textsuperscript{3}\\[8pt]
\normalsize \textsuperscript{1}VIT-AP University\quad \texttt{yandapallisanthoshashish@gmail.com}\\
\normalsize \textsuperscript{2}Independent Researcher\quad \texttt{ireddirakshitha@gmail.com}\\
\normalsize \textsuperscript{3}Independent Researcher\quad \texttt{yaswanth169choudary@gmail.com}}
\date{}

\begin{document}
\maketitle

\begin{abstract}
Phones and other battery-powered devices that share data without a dependable network must decide when to send as well as what. Delta-state CRDTs reduce what replicas exchange but leave the timing open. We compare four ways to choose it: immediate synchronization, a fixed period that counts contacts, a rule-based controller (BW-$\delta$Sync) that reads bandwidth, connectivity, battery, pending size and urgency, and an agent on each device that learns its own period. A simulator models five replicas sharing a grow-only set in five synthetic scenarios with 200 seeds each; devices switch off at empty battery, and senders learn a receiver's state only from acknowledgements and received data. Under the same compression policy, the rules saved no bytes over immediate synchronization. In four scenarios they used 9--13\% less modelled energy per delivered megabyte without compression and 15--23\% less with it, but in every scenario some fixed period delivered as much within 30 ticks (to within two points) without the rules being measurably cheaper. Most of the saving came from starting fewer transmissions. In a follow-up experiment on new seeds, the learning agent, which replays its own log to find the period that would have worked best, improved on the rules in all five scenarios and on average stayed within two points of the best fixed period's delivery without knowing the scenario. A random choice of period did about as well where contacts were frequent; learning changed the outcome mainly where they were rare. Adaptivity should therefore be tested against simple and random baselines before it is credited. The findings are limited to this simulator, whose links never fail, and make no claim about deployed systems.
\end{abstract}


\section{Introduction}

Consider a team of field workers who record observations on their phones where there is no dependable network. Each phone must accept new records at once, keep them if the network disappears, and exchange them with colleagues' phones when two of them meet. The battery has to last until the next chance to charge, and a phone that dies stops recording as well as sharing. Relief work, rural health visits and infrastructure inspection can all take this form.

Software for such settings exists. Applications that keep working offline and reconcile later are a central goal of local-first software~\cite{kleppmann2019}, and at least one commercial database synchronizes phones directly over Bluetooth, peer-to-peer Wi-Fi or a local network, using Conflict-free Replicated Data Types (CRDTs) to merge concurrent edits~\cite{ditto}. CRDTs let replicas accept updates independently and still converge~\cite{shapiro2011}, and delta-state CRDTs exchange small fragments of state instead of the whole of it~\cite{almeida2018,enes2019}. These techniques determine \emph{what} to send. A device on battery must also decide \emph{when} to send and whether to compress.

\paragraph{Why timing matters.} Starting a transmission has a cost that does not depend on how much is sent, so many small messages can cost more than a few large ones; measurements of mobile networks found substantial energy spent after a transfer had already finished~\cite{balasubramanian2009}. Mobile platforms act on the same idea: when a device is idle, Android's Doze mode defers background network access to periodic maintenance windows~\cite{doze}. But waiting has a price too. Data held back arrives later, and a contact that is skipped may not come again.

\paragraph{Why adaptivity needs testing.} It is tempting to resolve this tension with a controller that adapts to several runtime signals at once: bandwidth, connectivity, battery, backlog and urgency. Each signal is plausible, and each adds something to collect, tune, test and explain. A designer should therefore know whether the signals earn their place. That is easy to misjudge. A controller that both waits and compresses can beat a baseline that does neither, without its adaptivity contributing anything, and an evaluation in which batteries never run out cannot show what saved energy is worth. An earlier version of this study made mistakes of this kind (Section~\ref{sec:redesign}).

\paragraph{Questions.} This paper asks whether multi-signal scheduling is worth it, and whether learning is a better way to adapt, in four questions:
\begin{description}[leftmargin=2.8em,labelwidth=2.4em,itemsep=2pt]
\item[RQ1] Under the same compression policy, does adaptive scheduling use fewer bytes or less energy per delivered byte than immediate synchronization?
\item[RQ2] Does it do better than a fixed period?
\item[RQ3] Do the answers survive changes to the modelling assumptions and controller settings?
\item[RQ4] Can an agent on each device learn when to synchronize, and does it do better than hand-written rules or a fixed period?
\end{description}
The answers are: energy per delivered megabyte yes, in four of five scenarios, but bytes no (RQ1); no (RQ2); and the energy result is stable while byte results depend on the assumptions (RQ3). A learning agent improved on the hand-written rules in all five scenarios and came close to the best fixed period in each without being told which it was, but in most scenarios it did no better than choosing periods at random (RQ4).

\paragraph{Contributions.} None of delta computation, batching, compression or adaptive scheduling is new, and we claim no new mechanism. The contribution is the evaluation:
\begin{itemize}[itemsep=2pt]
\item a comparison that separates the effect of timing from that of compression, charges for learning what a receiver holds, and lets batteries run out;
\item a result, partly negative, under comparisons and decision rules fixed before the evaluation seeds were run: a simple count of contacts does as well as the multi-signal rules;
\item a learning agent that chooses its own period from what its device can observe, tested on fresh seeds against the rules, every fixed period and a random control (Section~\ref{sec:learning});
\item an accounting of where the energy saving comes from, which explains why the simple rule suffices here (Section~\ref{sec:mechanism});
\item practical guidance for synchronization designers, with the conditions under which it should not be trusted (Section~\ref{sec:practice}).
\end{itemize}

\section{Related Work}

\paragraph{Delta-state CRDTs.} A state-based CRDT merges states with a join that is associative, commutative and idempotent~\cite{shapiro2011}. Delta-mutators return small states merged by the same join~\cite{almeida2018}. Enes et al.~\cite{enes2019} identify redundant propagation in delta synchronization, derive optimal deltas from join decompositions, and avoid propagating delta groups back to where they came from. Our acknowledgement mode applies that last idea.

\paragraph{Constrained and volatile networks.} Guidec et al.\ study delta-state synchronization in opportunistic networks~\cite{guidec2021}, compare algorithms for several CRDT families there~\cite{guidec2023}, and have more recently studied relay-assisted synchronization~\cite{guidec2026}. PS-CRDTs combine CRDTs with publish/subscribe for volatile environments~\cite{barreto2023}. ConflictSync reconciles divergent states with Bloom filters and rateless invertible Bloom lookup tables~\cite{gomes2026}. Nair et al.~\cite{nair2026} model consistency and atomicity for offline-first applications whose peers are sparsely connected and hold only part of the data. Kadjo et al.~\cite{kadjo2026} adapt a delta-state CRDT's grouping threshold from acknowledgements and timeouts and bound waiting with a timer; runtime adaptation of delta propagation is therefore not new.

\paragraph{Energy-aware communication.} The energy consequences of how and when a phone communicates have been studied well outside CRDTs, including measurement of mobile network energy use and its implications for applications~\cite{balasubramanian2009}, and energy--delay trade-offs in smartphone applications~\cite{ra2010}. Barr and Asanovi\'c~\cite{barr2006} show that compressing before wireless transmission saves energy only when computation costs less than the transmission it avoids, which motivates our energy-based compression rule. Schmidt et al.~\cite{schmidt2014} reduce the energy cost of differential synchronization on mobile devices, and Petroni et al.~\cite{petroni2018} adapt synchronization chunk size on low-power IoT links. A benefit from batching is therefore an expected result; what we test is what adaptivity adds in a delta-CRDT setting. 

\paragraph{Learning when to act.} Choosing among a few options from observed rewards is the multi-armed bandit problem, for which simple rules such as UCB and $\varepsilon$-greedy are standard~\cite{auer2002}. When the reward of every option can be computed after the fact, not only that of the option chosen, a learner can instead follow the one that would have done best so far~\cite{cesabianchi2006}. We test both ideas; neither is new. This discussion is selective, not a systematic review.

\section{System Model}

\paragraph{Data and contacts.} Five replicas share a grow-only set. Each update is immutable, with an origin, a sequence number, a size, a creation tick and an urgency in $[0,1]$; merge is set union, so the minimal delta between states is their difference~\cite{enes2019}. Time advances in 250 ticks. Replicas create updates at random during the first 200. Each unordered pair is in contact independently with a fixed probability per tick, giving one synchronization opportunity in each direction, processed in turn. Sent data arrive within the tick; data messages are never lost. Bandwidth and connectivity belong to the sending replica and affect only decisions, not transfer time.

\paragraph{Receiver knowledge.} A sender does not read the receiver's state. After merging data, a receiver replies with, for each origin, the highest unbroken sequence number it holds and any further updates beyond a gap. The reply is $16 + 8\times\text{origins} + 8\times\text{exceptions}$ bytes, the receiver pays its energy, and it arrives one tick later. A replica also treats a peer that sent it an update as holding it. The sender's knowledge is the union of what it has learned, so duplicated or stale replies cannot shrink it. The \emph{pending delta} is what the sender holds and does not know the receiver to hold.

\paragraph{Energy and battery.} A data transmission of $b$ bytes costs $5 + 0.0008\,b$ energy units, plus 2 if compressed; a reply of $r$ bytes costs $0.0008\,r$; receiving data is free. Compression is modelled as a size ratio of 0.6. One unit drains 0.0004 of a battery, each idle tick drains a further 0.0004, and each charging tick adds 0.01. All constants are assumed, not measured.

A device whose battery reaches zero is off: it creates, sends, receives and merges nothing, keeps its stored state, and restarts when charging raises it to 0.02. A transmission starts only if the battery covers its whole cost. Updates that arise at a device while it is off are counted as \emph{dropped}.

\section{Methods Compared}

\subsection{The adaptive controller}

\begin{figure}[t]
\centering
\includegraphics[width=0.84\linewidth]{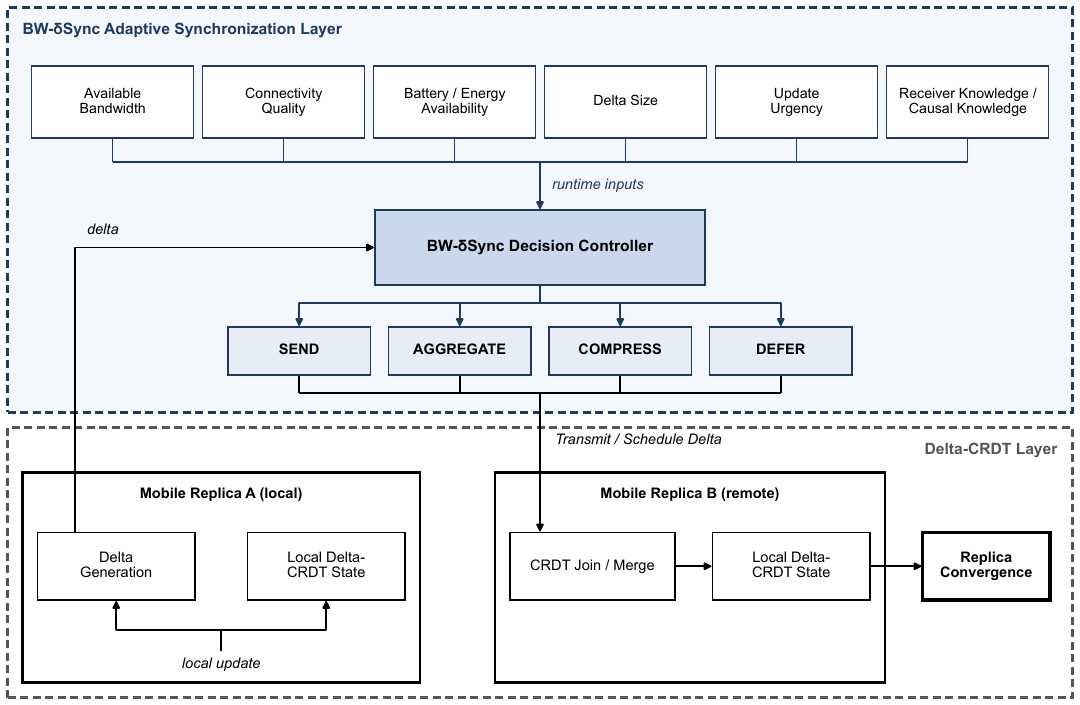}
\caption{\bw{} as a decision layer above Delta-CRDT replication (schematic).}
\label{fig:arch}
\end{figure}

\bw{} scores each opportunity at which data is pending (Figure~\ref{fig:arch}). With pending size $\Qeff > 0$ bytes, bandwidth $w$, normalized bandwidth $B = \min(w/500\,\text{kbps}, 1)$, connectivity $C$, battery $E$, $Q = \min(\Qeff/64{,}000, 1)$ and $U$ the highest pending urgency,
\[
A = 0.4B + 0.3C + 0.3E, \qquad P = 0.6U + 0.4Q .
\]
The base action is \act{send} if $A, P \ge 0.5$; \act{aggregate} (wait) if only $A \ge 0.5$; \act{compress} if only $P \ge 0.5$; and \act{defer} (wait) otherwise. Then, in order: \act{aggregate} becomes \act{send} if $Q > 0.7$; if $U \ge 0.9$ the action is \act{send} when $B \ge 0.5$ and \act{compress} otherwise; and if $E < 0.05$ without charging, \act{send} becomes \act{compress} when $P \ge 0.5$ and \act{defer} otherwise.

\begin{figure}[t]
\centering
\includegraphics[width=0.84\linewidth]{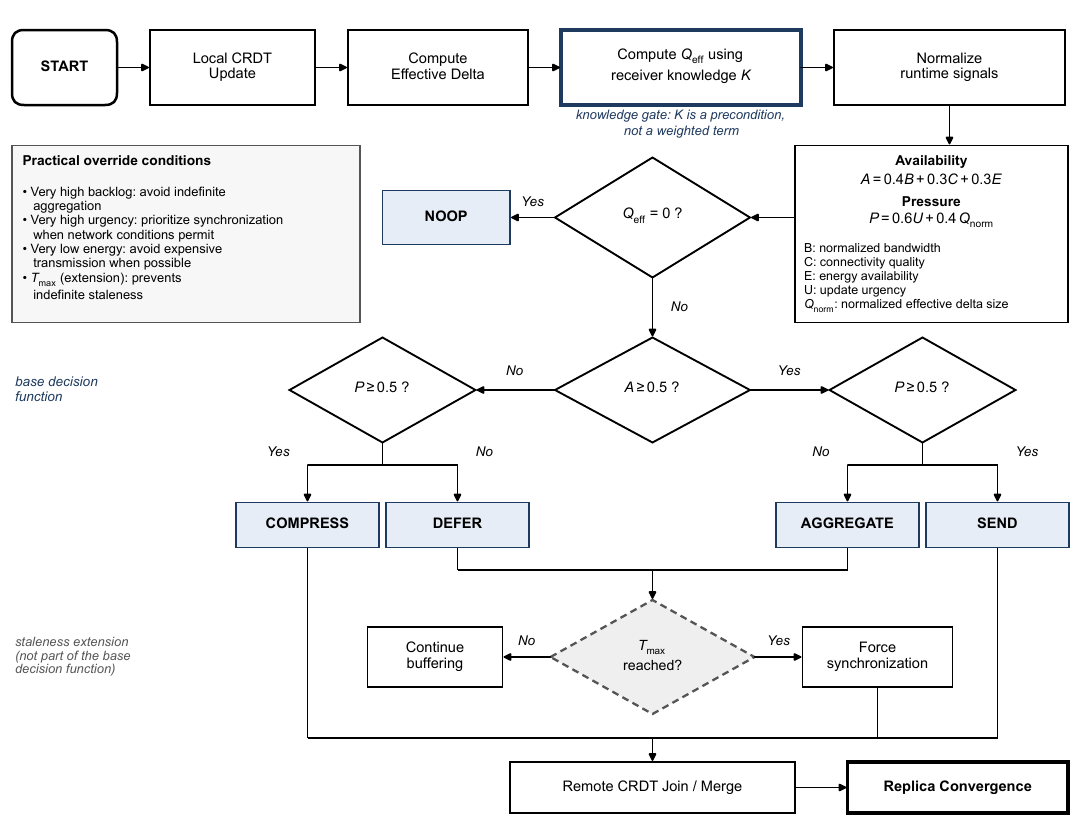}
\caption{Decision workflow (simplified). The exact rules are those in the text.}
\label{fig:flow}
\end{figure}

\bwt{} adds a staleness rule: if the result is \act{aggregate} or \act{defer} and more than 30 ticks have passed since this sender last transmitted to this receiver, or it never has, it transmits. The timer follows transmissions, not the age of updates, and is not a bound on delivery delay. Figure~\ref{fig:flow} summarizes the workflow. The controller is evaluated as \bwt{}, because the base controller has no rule that guarantees eventual transmission.

\subsection{Separating timing from compression}
\label{sec:timing}

Three timing rules are combined with controlled compression policies: \emph{immediate} (at every opportunity with data pending), \emph{fixed period}, and \bwt{}'s timing. In the controlled variants the timing rule only decides whether to transmit, and the policy chooses the form: \emph{never} compress, \emph{always} compress, or the \emph{energy rule}, which compresses when it saves energy, here above 6{,}250 bytes. We also report \emph{original} \bwt{}, which uses its own choice of compression.

\paragraph{The fixed period counts contacts, not time.} With period $p$, each ordered pair transmits at the first of every $p$ opportunities, counting only those at which both devices are on and the sender has data pending. The primary comparisons use $p=5$, and $p=1$ is immediate synchronization. Periods are therefore measured in \emph{opportunities}, not ticks, and the rule needs one counter per neighbour and no clock. Since a pair meets on average once every $1/p_c$ ticks, where $p_c$ is the contact probability, five opportunities span on average about 17 ticks or more at $p_c = 0.30$ and about 62 or more at $p_c = 0.08$.

\section{Evaluation Protocol}
\label{sec:protocol}

\subsection{Scenarios}

Table~\ref{tab:scenarios} gives the five scenarios. Each is re-seeded for every run, and every method replays the same trace. In \scn{degrading} the link worsens until tick 125 and then recovers. In \scn{bursty}, $p_{\mathrm{urg}}$ is 0.80 in the first 5 of every 40 ticks. Only \scn{low battery} includes charging, at ticks 0--9 and 150--159.

\begin{table}[t]
\centering
\caption{Scenario parameters. $p_c$: contact probability per pair and tick; $p_u$: update probability per replica and tick; $p_{\mathrm{urg}}$: probability of urgency 0.95 (otherwise uniform on 0.05--0.4); $E_0$: initial battery. 1\,kB = 1000 bytes. Ranges are uniform.}
\label{tab:scenarios}
\small
\begin{tabular}{@{}lccccccc@{}}
\toprule
Scenario & $p_c$ & $p_u$ & Size (kB) & $p_{\mathrm{urg}}$ & $E_0$ & Bandwidth (kbps) & Connectivity \\
\midrule
Stable & 0.30 & 0.30 & 1--15 & 0.05 & 0.90 & 300--500 & 0.75--1.0 \\
Degrading & 0.30 & 0.30 & 1--15 & 0.05 & 0.80 & $450\to40\to450$ & $0.9\to0.2\to0.9$ \\
Low battery & 0.30 & 0.30 & 1--15 & 0.10 & 0.12 & 100--400 & 0.4--0.9 \\
Bursty & 0.25 & 0.25 & 1--10 & 0.80/0.03 & 0.70 & 80--350 & 0.3--0.9 \\
Intermittent & 0.08 & 0.30 & 0.5--50 & 0.08 & 0.70 & 50--500 & 0.2--1.0 \\
\bottomrule
\end{tabular}
\end{table}

The scenarios are synthetic, but each isolates a condition a mobile designer would recognize. \scn{Stable} resembles a team working side by side; \scn{degrading}, a team passing through an area of poor coverage; \scn{low battery}, devices that start nearly empty with brief chances to charge; \scn{bursty}, an incident that produces urgent reports in clusters; and \scn{intermittent}, people who meet rarely and exchange larger items such as photographs. These readings are illustrations to aid interpretation. No parameter was fitted to data from such settings.

\subsection{Metrics and comparisons}

The unit of delivery is an (update, other replica) pair. \textbf{DR30} is the share of \emph{offered} pairs delivered within 30 ticks, so dropped updates count as failures. \textbf{Byte cost} is data plus reply bytes divided by delivered payload bytes. \textbf{Energy cost} is total transmission, compression and reply energy divided by delivered payload megabytes; idle drain is excluded. Four comparisons were fixed in advance:
\begin{description}[leftmargin=2.8em,labelwidth=2.4em,itemsep=2pt]
\item[P1] \bwt{} against immediate, with no compression;
\item[P2] the same, with the energy rule;
\item[P3] \bwt{} against the fixed period, $p=5$, with the energy rule;
\item[M1] original \bwt{} against immediate with the energy rule, a whole-method comparison that supports no claim about timing.
\end{description}

\subsection{Statistics and decision rules}

A ten-seed pilot reported only the spread of paired differences and set the number of evaluation seeds at 200, the maximum allowed. Intervals are paired percentile bootstrap intervals for the mean difference (DR30) or mean log ratio (costs), with 100{,}000 resamples at level $1-0.05/12$, adjusting for the 12 comparisons in each scenario. Margins of practical equivalence are $\pm2$ points for DR30 and 0.98--1.02 for cost ratios. An interval wholly beyond a margin is \emph{better} or \emph{worse}, wholly inside is \emph{equivalent}, and otherwise \emph{inconclusive}.

A comparison \emph{succeeds} for a cost if the cost is better and DR30 is not worse, meaning that the lower bound of its interval is above $-2$ points. A scheduling benefit requires both P1 and P2 to succeed. An adaptivity benefit requires P3 to succeed and no fixed period in $\{1,2,3,5,8,12\}$ to dominate \bwt{}. A period \emph{dominates} on a cost if its DR30 is not worse than \bwt{}'s, in the same sense, and \bwt{} is not better on that cost.

The protocol was written after development runs on five other seeds, whose results informed the hypotheses, and was frozen before the pilot and evaluation seeds were run. It was not registered with any external body.

\subsection{Why the evaluation was redesigned}
\label{sec:redesign}

An earlier version of this study used one seed per scenario, gave senders exact knowledge of receiver state, and let devices with empty batteries keep transmitting. It reported byte savings over a baseline that compressed only deltas above 64{,}000 bytes. Because every converged delta strategy then carried the same payload before compression, those savings came from compressing more often rather than from timing. The design above addresses each of these points, and the earlier figures should not be compared with those below.

\section{Results}

All 12{,}000 runs of the main experiment completed. Twelve of the 60 primary intervals, all for cost metrics in \scn{low battery} and \scn{intermittent}, were wider than the planned precision and are marked $\dagger$.

\begin{table}[t]
\centering
\caption{Primary comparisons over 200 seeds: estimate and adjusted interval. DR30 is a difference in percentage points (positive favours \bwt{}); costs are ratios (below 1 favours \bwt{}). $+$ better, $-$ worse, $=$ equivalent, ? inconclusive; $\dagger$ precision target missed.}
\label{tab:primary}
\footnotesize
\begin{tabular}{@{}llll@{}}
\toprule
 & DR30 (points) & Byte cost (ratio) & Energy cost (ratio) \\
\midrule
\multicolumn{4}{@{}l}{\textit{Stable}} \\
P1 & $+6.1\;[+5.7,\,+6.5]^{+}$ & $1.026\;[1.021,\,1.031]^{-}$ & $0.908\;[0.903,\,0.912]^{+}$ \\
P2 & $+13.3\;[+12.9,\,+13.7]^{+}$ & $1.010\;[1.007,\,1.013]^{=}$ & $0.814\;[0.811,\,0.818]^{+}$ \\
P3 & $-8.2\;[-8.7,\,-7.6]^{-}$ & $0.993\;[0.990,\,0.997]^{=}$ & $1.062\;[1.058,\,1.065]^{-}$ \\
M1 & $-5.7\;[-6.1,\,-5.3]^{-}$ & $1.607\;[1.601,\,1.613]^{-}$ & $1.164\;[1.159,\,1.170]^{-}$ \\
\midrule
\multicolumn{4}{@{}l}{\textit{Degrading}} \\
P1 & $+5.2\;[+4.9,\,+5.6]^{+}$ & $1.028\;[1.023,\,1.034]^{-}$ & $0.909\;[0.904,\,0.914]^{+}$ \\
P2 & $+12.1\;[+11.7,\,+12.5]^{+}$ & $1.008\;[1.005,\,1.012]^{=}$ & $0.810\;[0.807,\,0.814]^{+}$ \\
P3 & $-6.8\;[-7.3,\,-6.3]^{-}$ & $0.993\;[0.988,\,0.997]^{=}$ & $1.058\;[1.053,\,1.063]^{-}$ \\
M1 & $+1.4\;[+0.9,\,+1.9]^{=}$ & $1.323\;[1.315,\,1.332]^{-}$ & $0.992\;[0.984,\,1.000]^{=}$ \\
\midrule
\multicolumn{4}{@{}l}{\textit{Low battery}} \\
P1 & $+0.4\;[+0.1,\,+0.7]^{=}$ & $0.981\;[0.965,\,0.998]^{?}$\,$\dagger$ & $0.895\;[0.879,\,0.910]^{+}$\,$\dagger$ \\
P2 & $+2.5\;[+2.1,\,+2.8]^{+}$ & $0.990\;[0.973,\,1.007]^{?}$\,$\dagger$ & $0.849\;[0.833,\,0.864]^{+}$\,$\dagger$ \\
P3 & $-1.9\;[-2.2,\,-1.5]^{?}$ & $1.053\;[1.036,\,1.070]^{-}$\,$\dagger$ & $1.116\;[1.098,\,1.135]^{-}$\,$\dagger$ \\
M1 & $+0.1\;[-0.2,\,+0.5]^{=}$ & $1.144\;[1.124,\,1.165]^{-}$\,$\dagger$ & $0.940\;[0.922,\,0.958]^{+}$\,$\dagger$ \\
\midrule
\multicolumn{4}{@{}l}{\textit{Bursty}} \\
P1 & $+9.4\;[+9.0,\,+9.8]^{+}$ & $1.019\;[1.014,\,1.023]^{?}$ & $0.866\;[0.862,\,0.869]^{+}$ \\
P2 & $+16.9\;[+16.3,\,+17.4]^{+}$ & $0.996\;[0.993,\,0.999]^{=}$ & $0.767\;[0.763,\,0.771]^{+}$ \\
P3 & $-10.0\;[-10.5,\,-9.4]^{-}$ & $0.993\;[0.990,\,0.996]^{=}$ & $1.074\;[1.070,\,1.078]^{-}$ \\
M1 & $+9.0\;[+8.5,\,+9.5]^{+}$ & $1.211\;[1.205,\,1.218]^{-}$ & $0.877\;[0.871,\,0.882]^{+}$ \\
\midrule
\multicolumn{4}{@{}l}{\textit{Intermittent}} \\
P1 & $-0.1\;[-0.3,\,+0.1]^{=}$ & $1.001\;[0.993,\,1.011]^{=}$ & $0.996\;[0.987,\,1.005]^{=}$ \\
P2 & $+0.1\;[-0.2,\,+0.3]^{=}$ & $1.004\;[0.994,\,1.014]^{=}$ & $0.993\;[0.984,\,1.003]^{=}$ \\
P3 & $+4.1\;[+3.4,\,+4.7]^{+}$ & $1.280\;[1.255,\,1.305]^{-}$\,$\dagger$ & $1.314\;[1.289,\,1.339]^{-}$\,$\dagger$ \\
M1 & $-5.2\;[-5.6,\,-4.7]^{-}$ & $1.280\;[1.255,\,1.305]^{-}$\,$\dagger$ & $1.243\;[1.220,\,1.267]^{-}$\,$\dagger$ \\
\bottomrule
\end{tabular}
\end{table}

\subsection{RQ1: against immediate synchronization}

\begin{figure}[t]
\centering
\includegraphics[width=\linewidth]{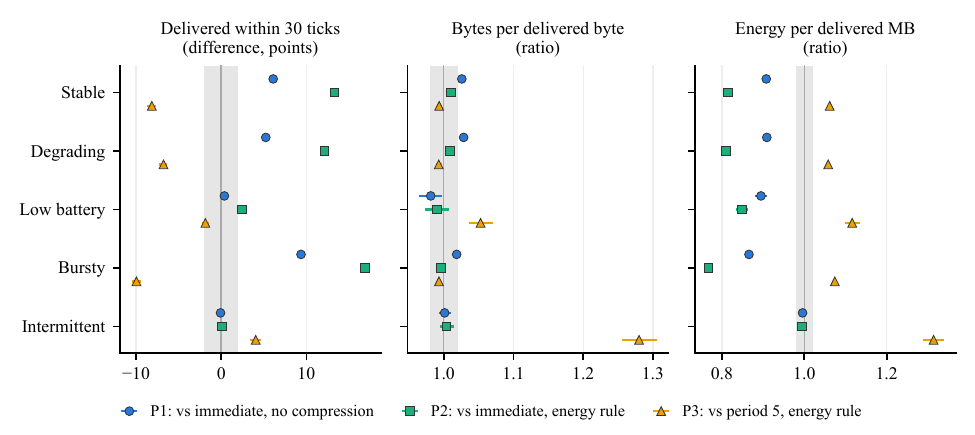}
\caption{Comparisons P1--P3 with adjusted intervals. The shaded band is the equivalence margin.}
\label{fig:forest}
\end{figure}

Table~\ref{tab:primary} and Figure~\ref{fig:forest} give the results. In \scn{stable}, \scn{degrading}, \scn{low battery} and \scn{bursty}, P1 and P2 both succeed for energy. \bwt{}'s energy per delivered megabyte was 0.87--0.91 times that of immediate synchronization without compression (P1) and 0.77--0.85 times with the energy rule (P2). With the energy rule it also delivered 2.5--16.9 points more of the offered pairs within 30 ticks. In \scn{intermittent} the two were equivalent on every metric. No scenario shows a byte benefit.

Energy cost must not be read as total energy saved. With batteries limiting the runs, immediate synchronization and \bwt{} spent similar total energy, within 4\% of each other under the energy rule; \bwt{} delivered more data with it, except in \scn{intermittent} (Table~\ref{tab:means}). Devices ran out of battery in every scenario.

The original controller fared worse than its controlled variant on bytes: in M1 it used 1.14--1.61 times the bytes per delivered byte of immediate synchronization with the energy rule, in every scenario, because it compresses less often than that rule does.

\begin{table}[t]
\centering
\caption{Means over 200 seeds (descriptive). Final: share of offered pairs delivered by the end. Energy/MB: per delivered payload megabyte. Off: number of battery shutdowns per run among five devices.}
\label{tab:means}
\footnotesize
\begin{tabular}{@{}lrrrrrr@{}}
\toprule
Method & DR30 \% & Final \% & Sent MB & Energy & Energy/MB & Off \\
\midrule
\multicolumn{7}{@{}l}{\textit{Stable}} \\
Immediate, never & 46.5 & 46.5 & 9.83 & 9,794 & 2,190 & 3.42 \\
Immediate, energy rule & 58.6 & 58.6 & 7.81 & 9,523 & 1,687 & 3.10 \\
Period 5, energy rule & 80.1 & 80.1 & 10.85 & 9,989 & 1,294 & 3.76 \\
\bwt{}, energy rule & 71.9 & 72.0 & 9.69 & 9,531 & 1,373 & 3.08 \\
\bwt{}, original & 52.9 & 53.0 & 11.35 & 10,029 & 1,964 & 3.60 \\
\midrule
\multicolumn{7}{@{}l}{\textit{Degrading}} \\
Immediate, never & 42.0 & 42.0 & 8.81 & 8,790 & 2,176 & 3.63 \\
Immediate, energy rule & 53.2 & 53.2 & 7.01 & 8,576 & 1,675 & 3.31 \\
Period 5, energy rule & 72.1 & 72.1 & 9.66 & 8,912 & 1,282 & 4.01 \\
\bwt{}, energy rule & 65.3 & 65.4 & 8.70 & 8,552 & 1,357 & 3.26 \\
\bwt{}, original & 54.6 & 54.7 & 9.53 & 8,738 & 1,661 & 3.43 \\
\midrule
\multicolumn{7}{@{}l}{\textit{Low battery}} \\
Immediate, never & 16.3 & 21.2 & 3.67 & 3,614 & 1,806 & 9.18 \\
Immediate, energy rule & 20.7 & 28.2 & 3.13 & 3,636 & 1,358 & 9.35 \\
Period 5, energy rule & 25.1 & 35.2 & 3.69 & 3,465 & 1,032 & 9.49 \\
\bwt{}, energy rule & 23.2 & 32.0 & 3.54 & 3,534 & 1,152 & 9.38 \\
\bwt{}, original & 20.8 & 29.3 & 3.74 & 3,574 & 1,277 & 9.46 \\
\midrule
\multicolumn{7}{@{}l}{\textit{Bursty}} \\
Immediate, never & 55.1 & 55.1 & 6.78 & 7,294 & 2,414 & 3.19 \\
Immediate, energy rule & 66.6 & 66.6 & 5.25 & 7,167 & 1,960 & 3.10 \\
Period 5, energy rule & 93.4 & 93.6 & 7.40 & 7,203 & 1,399 & 2.79 \\
\bwt{}, energy rule & 83.5 & 83.6 & 6.57 & 6,915 & 1,503 & 2.59 \\
\bwt{}, original & 75.6 & 75.8 & 7.24 & 7,160 & 1,718 & 2.99 \\
\midrule
\multicolumn{7}{@{}l}{\textit{Intermittent}} \\
Immediate, never & 18.6 & 18.7 & 9.77 & 8,110 & 1,468 & 4.66 \\
Immediate, energy rule & 27.2 & 27.4 & 9.46 & 8,122 & 994 & 4.71 \\
Period 5, energy rule & 23.2 & 32.7 & 8.89 & 7,366 & 752 & 2.62 \\
\bwt{}, energy rule & 27.2 & 27.4 & 9.54 & 8,111 & 988 & 4.76 \\
\bwt{}, original & 22.0 & 22.2 & 9.75 & 8,141 & 1,238 & 4.74 \\
\bottomrule
\end{tabular}
\end{table}

\subsection{Where the saving comes from}
\label{sec:mechanism}

This analysis was not part of the frozen protocol. It is descriptive and supports no additional claim.

In the model, energy is the sum of a fixed cost per transmission, a fixed cost per compression and a cost per byte, so energy per delivered megabyte can be split exactly into those parts (Table~\ref{tab:mechanism}). In the four scenarios where P2 succeeds, \bwt{} made roughly half as many transmissions per delivered megabyte as immediate synchronization, and the fixed cost of starting them accounts for 74--80\% of the difference in mean energy cost. Most of the rest comes from compressing fewer, larger messages. The cost of the bytes themselves hardly changed, which is consistent with the absence of a byte benefit.

The table also shows why a counter is enough here. Period 5 made fewer transmissions per delivered megabyte than \bwt{} in every scenario. What saves energy in this model is how rarely a sender starts, and counting contacts controls that directly. In \scn{intermittent}, deltas are already large when devices meet, so the fixed cost is only about 5\% of immediate synchronization's energy and there is little for \bwt{} to save.

\begin{table}[t]
\centering
\caption{Energy per delivered megabyte split into its parts, all with the energy rule (post hoc; means over 200 seeds). Starts: transmissions per delivered megabyte. Parts may not sum exactly because of rounding.}
\label{tab:mechanism}
\footnotesize
\begin{tabular}{@{}lrrrrr@{}}
\toprule
Method & Starts & Start energy & Compression & Bytes & Total \\
\midrule
\multicolumn{6}{@{}l}{\textit{Stable}} \\
Immediate & 86.9 & 435 & 146 & 1,106 & 1,687 \\
\bwt{} & 36.9 & 184 & 72 & 1,117 & 1,373 \\
Period 5 & 24.4 & 122 & 47 & 1,124 & 1,294 \\
\midrule
\multicolumn{6}{@{}l}{\textit{Degrading}} \\
Immediate & 86.8 & 434 & 146 & 1,095 & 1,675 \\
\bwt{} & 36.4 & 182 & 71 & 1,104 & 1,357 \\
Period 5 & 24.5 & 123 & 48 & 1,112 & 1,282 \\
\midrule
\multicolumn{6}{@{}l}{\textit{Low battery}} \\
Immediate & 63.5 & 318 & 107 & 934 & 1,358 \\
\bwt{} & 33.1 & 165 & 63 & 924 & 1,152 \\
Period 5 & 22.4 & 112 & 42 & 878 & 1,032 \\
\midrule
\multicolumn{6}{@{}l}{\textit{Bursty}} \\
Immediate & 125.1 & 625 & 188 & 1,147 & 1,960 \\
\bwt{} & 52.5 & 263 & 98 & 1,142 & 1,503 \\
Period 5 & 36.1 & 180 & 69 & 1,150 & 1,399 \\
\midrule
\multicolumn{6}{@{}l}{\textit{Intermittent}} \\
Immediate & 9.8 & 49 & 19 & 926 & 994 \\
\bwt{} & 8.3 & 42 & 17 & 929 & 988 \\
Period 5 & 3.7 & 18 & 7 & 727 & 752 \\
\bottomrule
\end{tabular}
\end{table}

\subsection{RQ2: against a fixed period}

\begin{figure}[t]
\centering
\includegraphics[width=\linewidth]{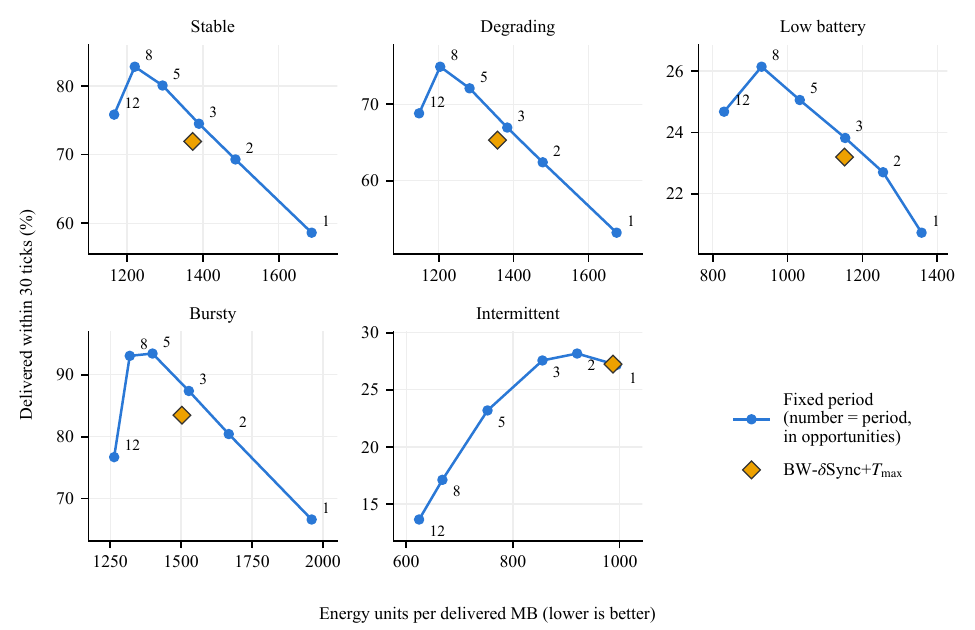}
\caption{Fixed periods, in opportunities, and \bwt{}, all with the energy compression rule; points are means over 200 seeds. Upper left is better. Axis ranges differ between panels.}
\label{fig:curve}
\end{figure}

P3 succeeds for neither cost in any scenario. In \scn{stable}, \scn{degrading} and \scn{bursty}, period 5 delivered 6.8--10.0 points more within 30 ticks than \bwt{}, whose energy cost was 6--7\% higher. In \scn{low battery}, \bwt{}'s energy cost was 12\% higher, with an inconclusive DR30 difference. In \scn{intermittent}, \bwt{} delivered 4.1 points more than period 5 but cost about 28\% more bytes and 31\% more energy, and shorter periods delivered as much. Across the curve, every scenario has at least one period that dominates \bwt{} in the sense of Section~\ref{sec:protocol} (Table~\ref{tab:dominate}, Figure~\ref{fig:curve}). The best period differs between scenarios, and Section~\ref{sec:learning} tests choosing it online.

\begin{table}[t]
\centering
\caption{Fixed periods (in opportunities) that dominate \bwt{} with the energy rule.}
\label{tab:dominate}
\small
\begin{tabular}{@{}lll@{}}
\toprule
Scenario & On byte cost & On energy cost \\
\midrule
Stable & 3, 5, 8, 12 & 3, 5, 8, 12 \\
Degrading & 3, 5, 8, 12 & 3, 5, 8, 12 \\
Low battery & 3, 5, 8, 12 & 3, 5, 8, 12 \\
Bursty & 3, 5, 8 & 3, 5, 8 \\
Intermittent & 1, 2, 3 & 1, 2, 3 \\
\bottomrule
\end{tabular}
\end{table}

\subsection{RQ3: sensitivity}

One assumption or setting was changed at a time on the same 200 seeds: receiver-knowledge model (exact, sent-only with and without learning from received data, acknowledgements without it); shutdown disabled and radio drain at 2, 0.5 and 0.25 times; a per-update 30-tick deadline instead of $T_{\max}$; a 64{,}000-byte threshold; compression ratio 0.4 and 0.8 and CPU cost 1 and 4; reply loss of 10\% and 30\%, 5-tick reply delay, a full wake-up cost per reply and 16-byte data headers; and 12 changes of controller weights and thresholds. These 31 settings can weaken a claim but were not allowed to create one.

The energy result for the first four scenarios held in all 31 settings, and \scn{intermittent} showed it in none (Table~\ref{tab:sens}). Byte successes appear in a minority of settings: with a 64{,}000-byte threshold (P2 only), with a 5-tick reply delay in four scenarios, and in \scn{low battery} under two knowledge models. Under the protocol these cannot establish a claim, but they show that byte comparisons depend on how quickly a sender learns what the receiver holds, which merits its own study.

\begin{table}[t]
\centering
\caption{Changed settings in which the scheduling comparisons succeed. S: stable; D: degrading; L: low battery; B: bursty; I: intermittent. $^a$Only P2 applies; elsewhere both P1 and P2 are required.}
\label{tab:sens}
\footnotesize
\begin{tabular}{@{}llccccc@{}}
\toprule
ID & Changed & S & D & L & B & I \\
\midrule
\multicolumn{7}{@{}l}{\textit{Energy cost}} \\
S2 & Receiver-knowledge model & 4/4 & 4/4 & 4/4 & 4/4 & 0/4 \\
S3 & No shutdown; radio drain & 4/4 & 4/4 & 4/4 & 4/4 & 0/4 \\
S4 & Per-update deadline & 1/1 & 1/1 & 1/1 & 1/1 & 0/1 \\
S5 & 64\,kB compression threshold$^a$ & 1/1 & 1/1 & 1/1 & 1/1 & 0/1 \\
S6 & Compression ratio and CPU cost & 4/4 & 4/4 & 4/4 & 4/4 & 0/4 \\
S7 & Reply loss, delay, overhead & 5/5 & 5/5 & 5/5 & 5/5 & 0/5 \\
S8 & Controller weights and thresholds & 12/12 & 12/12 & 12/12 & 12/12 & 0/12 \\
\midrule
\multicolumn{7}{@{}l}{\textit{Byte cost}} \\
S2 & Receiver-knowledge model & 0/4 & 0/4 & 2/4 & 0/4 & 0/4 \\
S3 & No shutdown; radio drain & 0/4 & 0/4 & 0/4 & 0/4 & 0/4 \\
S4 & Per-update deadline & 0/1 & 0/1 & 0/1 & 0/1 & 0/1 \\
S5 & 64\,kB compression threshold$^a$ & 1/1 & 1/1 & 1/1 & 1/1 & 0/1 \\
S6 & Compression ratio and CPU cost & 0/4 & 0/4 & 0/4 & 0/4 & 0/4 \\
S7 & Reply loss, delay, overhead & 1/5 & 1/5 & 1/5 & 1/5 & 0/5 \\
S8 & Controller weights and thresholds & 0/12 & 0/12 & 0/12 & 0/12 & 0/12 \\
\bottomrule
\end{tabular}
\end{table}

\paragraph{Without battery limits.} With shutdown disabled, DR30 was at least 99.8\% for immediate synchronization and \bwt{} everywhere, so the delivery advantage above arises only when batteries constrain the run. \bwt{} then used 18--24\% less total energy than immediate synchronization in four scenarios and 1\% less in \scn{intermittent}. Period 5 used less still, but in \scn{intermittent} it delivered only 65.5\% within 30 ticks (Table~\ref{tab:noshut}).

\begin{table}[t]
\centering
\caption{Shutdown disabled: mean total energy and DR30. All use the energy rule.}
\label{tab:noshut}
\footnotesize
\begin{tabular}{@{}lrrrrrr@{}}
\toprule
 & \multicolumn{3}{c}{Total energy} & \multicolumn{3}{c}{DR30 \%} \\
\cmidrule(lr){2-4}\cmidrule(l){5-7}
Scenario & Immediate & \bwt{} & Period 5 & Immediate & \bwt{} & Period 5 \\
\midrule
Stable & 17,564 & 14,230 & 13,323 & 100.0 & 100.0 & 100.0 \\
Degrading & 17,564 & 14,199 & 13,323 & 100.0 & 100.0 & 100.0 \\
Low battery & 17,555 & 14,435 & 13,309 & 100.0 & 100.0 & 100.0 \\
Bursty & 11,448 & 8,698 & 8,068 & 100.0 & 99.9 & 100.0 \\
Intermittent & 38,611 & 38,273 & 35,303 & 99.9 & 99.8 & 65.5 \\
\bottomrule
\end{tabular}
\end{table}

\paragraph{Recovery.} In a separate run, all devices then charged for 200 further ticks with no new updates. Final delivery rose for all methods but stayed below 100\%, since dropped updates are never delivered (Table~\ref{tab:recovery}). All accepted updates reached every replica in all runs shown, except in 21 of 200 period-5 runs of \scn{intermittent}.

\begin{table}[t]
\centering
\caption{Final delivery (\% of offered pairs) at tick 250 and after recovery. All use the energy rule.}
\label{tab:recovery}
\small
\begin{tabular}{@{}lccc@{}}
\toprule
Scenario & Immediate & \bwt{} & Period 5 \\
\midrule
Stable & $58.6 \to 75.7$ & $72.0 \to 86.5$ & $80.1 \to 92.3$ \\
Degrading & $53.2 \to 71.8$ & $65.4 \to 82.0$ & $72.1 \to 87.0$ \\
Low battery & $28.2 \to 42.9$ & $32.0 \to 51.4$ & $35.2 \to 57.1$ \\
Bursty & $66.6 \to 81.1$ & $83.6 \to 93.2$ & $93.6 \to 98.4$ \\
Intermittent & $27.4 \to 57.2$ & $27.4 \to 59.5$ & $32.7 \to 90.4$ \\
\bottomrule
\end{tabular}
\end{table}

\section{RQ4: Learning When to Synchronize}
\label{sec:learning}

The best fixed period depends on the scenario, which a device does not know. This section tests whether an agent on each device can find a good period while it runs. The experiment was added after the results above were known. Its methods, comparisons and verdict rules were written down before its evaluation seeds were run, but it is not part of the original protocol.

\subsection{The agent}

Each device runs its own agent and shares nothing with others. The agent observes how many bytes are pending for each peer, when they became pending and what a transmission costs. It is not told the receiver's state, whether data was delivered, the scenario or future contacts. Its action is a period $p \in \{1,2,3,5,8,12\}$, in opportunities. The reward of a period is
\[
R(p) = \frac{\text{bytes sent after waiting at most 30 ticks}}{\text{energy spent sending}},
\]
taken as a ratio of sums over all cycles so far. Long periods spread the fixed cost of a transmission but let data grow stale, and the reward balances the two.

\emph{Hindsight agent.} A device knows its own backlog and costs, so it can replay its log and compute what every period would have earned, not only the one it used. At each opportunity the agent does this over all its peers and waits according to the period with the highest reward so far, among those that have completed a cycle. Until one has, it sends. Beyond the list of periods and the 30-tick limit it has no parameters, and it uses no randomness. The replay is approximate, because other timing would also have changed what peers sent back.

\emph{Development.} We first tried a bandit agent (UCB and $\varepsilon$-greedy, seven settings) on 20 development seeds. It learns only from periods it has actually used, and it did no better than choosing periods at random: a device makes only tens of transmissions in a run, too few to try six options. The hindsight agent was then designed on the same development seeds and fixed.

\subsection{Comparison}

All methods use the energy compression rule and ran on 200 new seeds per scenario, 10{,}000 runs in total. The hindsight agent was compared with \bwt{} (L1); with the scenario's best fixed period (L2), chosen by DR30 on the \emph{original} seeds; with period 5 in every scenario (L3); and with a \emph{random} control that draws a new period after every transmission (L4). Metrics, margins and intervals are those of Section~\ref{sec:protocol}. The agent \emph{improves} on another method if it is better on DR30 or energy cost and not worse on the other, and \emph{matches} it if it is better on neither and worse on neither.

\begin{table}[t]
\centering
\caption{The hindsight agent against each alternative, over 200 new seeds. Signs and symbols as in Table~\ref{tab:primary}, with positive DR30 and ratios below 1 favouring the agent. Trade-off: better on one of DR30 and energy cost, not shown to be not worse on the other. Not shown: neither better nor shown to be as good.}
\label{tab:learn}
\scriptsize
\begin{tabular}{@{}llllll@{}}
\toprule
 & Against & DR30 (points) & Byte cost (ratio) & Energy cost (ratio) & Overall \\
\midrule
\multicolumn{6}{@{}l}{\textit{Stable}} \\
L1 & \bwt{} & $+9.5\;[+9.0,\,+10.0]^{+}$ & $1.003\;[0.999,\,1.006]^{=}$ & $0.926\;[0.922,\,0.930]^{+}$ & Improves \\
L2 & Best: period 8 & $-1.3\;[-1.9,\,-0.7]^{=}$ & $1.013\;[1.009,\,1.018]^{=}$ & $1.043\;[1.039,\,1.048]^{-}$ & Not shown \\
L3 & Period 5 & $+1.4\;[+0.8,\,+1.9]^{=}$ & $0.995\;[0.991,\,0.999]^{=}$ & $0.982\;[0.978,\,0.986]^{?}$ & Matches \\
L4 & Random & $+0.0\;[-0.5,\,+0.5]^{=}$ & $1.004\;[0.999,\,1.008]^{=}$ & $0.990\;[0.985,\,0.995]^{=}$ & Matches \\
\midrule
\multicolumn{6}{@{}l}{\textit{Degrading}} \\
L1 & \bwt{} & $+7.6\;[+7.1,\,+8.1]^{+}$ & $1.004\;[1.000,\,1.009]^{=}$ & $0.931\;[0.926,\,0.936]^{+}$ & Improves \\
L2 & Best: period 8 & $-1.5\;[-2.0,\,-1.0]^{?}$ & $1.015\;[1.010,\,1.020]^{?}$ & $1.047\;[1.041,\,1.052]^{-}$ & Not shown \\
L3 & Period 5 & $+1.0\;[+0.6,\,+1.5]^{=}$ & $0.994\;[0.989,\,0.999]^{=}$ & $0.983\;[0.978,\,0.988]^{?}$ & Matches \\
L4 & Random & $+0.3\;[-0.2,\,+0.7]^{=}$ & $1.002\;[0.997,\,1.007]^{=}$ & $0.989\;[0.984,\,0.995]^{=}$ & Matches \\
\midrule
\multicolumn{6}{@{}l}{\textit{Low battery}} \\
L1 & \bwt{} & $+1.4\;[+1.0,\,+1.7]^{=}$ & $0.908\;[0.893,\,0.923]^{+}$ & $0.881\;[0.867,\,0.896]^{+}$ & Improves \\
L2 & Best: period 8 & $-1.8\;[-2.2,\,-1.3]^{?}$ & $1.036\;[1.017,\,1.055]^{?}$ & $1.101\;[1.082,\,1.121]^{-}$ & Not shown \\
L3 & Period 5 & $-0.7\;[-1.1,\,-0.3]^{=}$ & $0.960\;[0.944,\,0.977]^{+}$ & $0.989\;[0.973,\,1.006]^{?}$ & Matches \\
L4 & Random & $-1.3\;[-1.7,\,-0.8]^{=}$ & $1.027\;[1.007,\,1.048]^{?}$ & $1.036\;[1.016,\,1.057]^{?}$ & Not shown \\
\midrule
\multicolumn{6}{@{}l}{\textit{Bursty}} \\
L1 & \bwt{} & $+10.4\;[+9.8,\,+11.0]^{+}$ & $1.009\;[1.006,\,1.012]^{=}$ & $0.932\;[0.928,\,0.936]^{+}$ & Improves \\
L2 & Best: period 5 & $+0.1\;[-0.5,\,+0.7]^{=}$ & $1.000\;[0.997,\,1.003]^{=}$ & $0.999\;[0.996,\,1.003]^{=}$ & Matches \\
L3 & Period 5 & $+0.1\;[-0.5,\,+0.7]^{=}$ & $1.000\;[0.997,\,1.003]^{=}$ & $0.999\;[0.996,\,1.003]^{=}$ & Matches \\
L4 & Random & $-0.1\;[-0.7,\,+0.5]^{=}$ & $1.003\;[1.000,\,1.007]^{=}$ & $1.003\;[0.999,\,1.008]^{=}$ & Matches \\
\midrule
\multicolumn{6}{@{}l}{\textit{Intermittent}} \\
L1 & \bwt{} & $-0.1\;[-0.5,\,+0.3]^{=}$ & $0.936\;[0.920,\,0.952]^{+}$ & $0.924\;[0.908,\,0.939]^{+}$ & Improves \\
L2 & Best: period 2 & $-1.1\;[-1.4,\,-0.7]^{=}$ & $0.992\;[0.974,\,1.010]^{?}$ & $0.991\;[0.973,\,1.009]^{?}$ & Matches \\
L3 & Period 5 & $+3.8\;[+3.2,\,+4.3]^{+}$ & $1.191\;[1.169,\,1.215]^{-}$ & $1.206\;[1.183,\,1.230]^{-}$ & Trade-off \\
L4 & Random & $+2.7\;[+2.2,\,+3.2]^{+}$ & $1.166\;[1.142,\,1.190]^{-}$ & $1.172\;[1.148,\,1.196]^{-}$ & Trade-off \\
\bottomrule
\end{tabular}
\end{table}

\begin{table}[t]
\centering
\caption{DR30 (\%) of every method on the new seeds. Worst gap: largest shortfall, in points over the five scenarios, from the best fixed period in the same scenario (descriptive).}
\label{tab:robust}
\footnotesize
\begin{tabular}{@{}lrrrrrrr@{}}
\toprule
Method & Stable & Degrading & Low battery & Bursty & Intermittent & Mean & Worst gap \\
\midrule
Hindsight agent & 81.2 & 72.9 & 24.3 & 94.0 & 27.0 & 59.9 & 1.8 \\
Bandit agent ($\varepsilon$-greedy) & 81.7 & 73.3 & 25.2 & 92.0 & 22.8 & 59.0 & 5.3 \\
Random period & 81.2 & 72.6 & 25.6 & 94.1 & 24.3 & 59.5 & 3.8 \\
\bwt{} & 71.7 & 65.2 & 23.0 & 83.6 & 27.1 & 54.1 & 10.8 \\
\midrule
Period 1 (immediate) & 58.7 & 53.3 & 20.7 & 67.0 & 27.0 & 45.3 & 26.9 \\
Period 2 & 69.3 & 62.4 & 22.7 & 80.7 & 28.1 & 52.6 & 13.2 \\
Period 3 & 74.3 & 66.9 & 23.7 & 87.6 & 27.5 & 56.0 & 8.2 \\
Period 5 & 79.8 & 71.8 & 25.0 & 93.9 & 23.3 & 58.8 & 4.8 \\
Period 8 & 82.5 & 74.4 & 26.1 & 93.2 & 17.3 & 58.7 & 10.8 \\
Period 12 & 75.5 & 68.7 & 24.4 & 76.0 & 13.8 & 51.7 & 17.8 \\
\bottomrule
\end{tabular}
\end{table}

\paragraph{Learning improved on the rules everywhere.} The agent improves on \bwt{} in all five scenarios (Table~\ref{tab:learn}). Its energy cost was 7--12\% lower, and it delivered 7.6--10.4 points more within 30 ticks in \scn{stable}, \scn{degrading} and \scn{bursty}, with equivalent delivery in the other two. It does so with less information: it reads neither bandwidth, connectivity, battery level nor urgency.

\paragraph{It came close to the best period, at a cost.} The agent matches the best fixed period in \scn{bursty} and \scn{intermittent}. In the other three it delivered 1.3--1.8 points less and used 4--10\% more energy per delivered megabyte. That is the price of not knowing the scenario. What it offers instead is safety. No single fixed period was good everywhere: across the five scenarios the largest shortfall in DR30 from the best period was 1.8 points for the agent, 4.8 for period 5 and at least 8.2 for every other period (Table~\ref{tab:robust}).

\paragraph{Most of the gain did not need learning.} The random control is the sobering comparison. The agent matches it in \scn{stable}, \scn{degrading} and \scn{bursty}, and is not shown to be as good in \scn{low battery}. Only in \scn{intermittent} did learning visibly change the outcome, delivering 2.7 points more for 17\% more energy per delivered megabyte. Any mixture of moderate waits avoids the waste of sending at every contact, so where contacts are frequent there is little left to learn. Learning matters where waiting is dangerous: under rare contacts the agent settled on periods of one to three, as the best fixed periods there suggest.

\section{Discussion}

\subsection{Interpretation}

Against sending at every contact, waiting helps here: it spreads the fixed cost of a transmission over more data, so a limited battery delivers more. This agrees with the wider literature on energy and batching. It does not follow that the decision needs five signals. In each scenario a counter per neighbour, with a suitable period, did as well or better on the outcomes measured, and it is simpler to implement, test and explain. The exception to any single choice of period is instructive: under rare contacts a long period skips opportunities that will not soon return, and there short periods or immediate synchronization were the competitive choices.

The learning agent sharpens this reading. An agent that looked only at its own backlog and costs did better than rules that read five signals, so reading more signals did not mean deciding better. But random periods also delivered more than the rules in the four frequent-contact scenarios (Table~\ref{tab:robust}), so there the agent's advantage over the rules cannot be credited to learning. An evaluation without such a control would have credited learning with a gain that comes mostly from waiting at all.

\subsection{What this could mean in practice}
\label{sec:practice}

A shutdown matters to a user as more than an energy figure. In the model, as on a real phone, a device that is off neither records nor shares. Immediate synchronization in \scn{stable} delivered 58.6\% of the offered pairs within 30 ticks and period 5 delivered 80.1\%, from the same initial battery. If a similar effect held in the field, the timing rule would influence how much of a team's work reached colleagues at all.

The results are simulated, so the following are starting points to test, not recommendations proven for deployment:
\begin{enumerate}[itemsep=2pt]
\item \textbf{Try a contact counter first.} When peers meet often, sending at every third to eighth useful contact is a simple candidate; those periods dominated the adaptive controller in all four frequent-contact scenarios.
\item \textbf{When contacts are rare, do not skip them.} In \scn{intermittent}, only periods of one to three were competitive.
\item \textbf{If contact rates are unknown or vary, let the device choose.} The hindsight agent was never far from the best period in any scenario and has little to tune. If contacts are known to be frequent, a fixed period is simpler and at least as good.
\item \textbf{Decide compression by break-even size.} If compressing costs $c$ units, sending costs $e$ units per byte and the size ratio is $\rho$, compression saves energy only above $c/(e(1-\rho))$ bytes. All three can be measured on the target device.
\item \textbf{Measure the fixed cost of a transmission.} It drove the saving here. If it is small relative to the cost of the data, as in \scn{intermittent}, scheduling has little to save.
\item \textbf{Compare any adaptive controller with the best of several periods and with a random choice}, not only with immediate synchronization. Against the weaker baseline alone, \bwt{} would have looked successful.
\end{enumerate}

Platform policy also constrains these choices. Android can defer an application's network access to maintenance windows~\cite{doze}, and its WorkManager library lets work be made conditional on network type, charging and battery not being low~\cite{workmanager}. An application may thus be unable to transmit at every contact, and some battery-aware scheduling is available without a custom controller. We did not model either.

\subsection{What the model leaves out}

Several omissions could change the size, or the direction, of these effects on real devices. Finding a peer and setting up a connection costs time and energy, and would favour fewer, larger exchanges if charged per transmission; if discovery runs continuously, its cost might instead dwarf what scheduling can save. Cellular radios can stay in a high-power state after a transfer~\cite{balasubramanian2009}, so the cost of starting depends on what else the phone is sending. Real contacts have durations, cluster in time and can end mid-transfer, which penalizes large batches. The adaptive controller might gain from this, because bandwidth and connectivity affect only its decisions in our model and never the outcome of a transfer. That is a real limit on the negative result: signals that carry no consequence in the model cannot be shown to be useful by it.

\section{Limitations}

\begin{itemize}[itemsep=2pt]
\item \textbf{Simulation only.} Synthetic traces; no physical devices, real networks, transfer time, data loss or operating-system scheduling.
\item \textbf{Link signals without consequences.} Bandwidth and connectivity inform the controller but do not affect transfers, which may understate the value of adapting to them.
\item \textbf{Assumed constants.} Energy, drain, charging and compression values are uncalibrated. Receiving data is free, which favours methods that receive more often.
\item \textbf{Small scale.} One data type, five replicas, 250 ticks. Updates created in the last 30 ticks have a shorter delivery window, for every method alike.
\item \textbf{One controller.} Rules and weights were chosen by hand. The results do not show that no adaptive policy can beat a fixed period.
\item \textbf{Learning agent added later.} It was designed after the main results were known. Its reward uses the same 30-tick limit as DR30, which favours it on that metric, and it was not put through the sensitivity tests of RQ3. Conditions were steady within most scenarios, so its ability to follow change was barely tested.
\item \textbf{Fixed-period comparison.} The best period was identified after the fact for each scenario; a deployment would have to choose it without that knowledge.
\item \textbf{Statistics.} Intervals are adjusted within a scenario, not across scenarios or sensitivity settings. Sensitivity settings change one factor at a time. Twelve primary intervals missed the precision target.
\item \textbf{Design independence.} The hypotheses were informed by earlier runs, and the controller and the evaluation come from the same authors.
\end{itemize}

\section{Future Work}

The limitations suggest an order of work, starting with what could most easily overturn the findings.
\begin{enumerate}[itemsep=2pt]
\item \textbf{Give the link signals consequences.} Add transfer time, contact duration and loss to the simulator, so that sending on a poor link can fail. This is the fairest test of whether adapting to bandwidth and connectivity pays.
\item \textbf{Calibrate on devices.} Measure start-up, per-byte, receive, discovery and compression energy on several phones over Bluetooth and Wi-Fi, and repeat the evaluation with those values.
\item \textbf{Replay recorded contacts.} Replace independent random contacts with recorded human-contact traces, in which meetings cluster and some pairs rarely meet.
\item \textbf{Test learning where it could matter.} The agent's choices changed the outcome most under rare contacts. Settings where contact rates change during a run, or differ between peers, would show whether it can follow change, and whether a period per peer or discounting old experience helps. Agents could also learn from acknowledgements which data was redundant.
\item \textbf{Test signals one at a time.} Removing each input in turn would show whether any of the five contributes, rather than judging them only together.
\item \textbf{Study acknowledgement delay.} Byte results changed when replies were delayed, so the cost of not knowing what a receiver holds deserves a study of its own.
\item \textbf{Widen the setting.} Include CRDTs with removals and causal metadata, partial replication, and more replicas.
\item \textbf{Deploy a prototype.} A field trial of a contact counter inside an offline-first application would test whether delivery and battery life improve for users. Its protocol should be registered externally in advance.
\end{enumerate}

\section{Conclusion}

In a simulation with 200 seeds per scenario, battery shutdown and acknowledgement-based knowledge, adaptive scheduling of delta-CRDT synchronization delivered more data per unit of communication energy than immediate synchronization in four of five scenarios, but saved no bytes per delivered byte. In every scenario at least one fixed period, chosen after the fact, delivered as much within 30 ticks, to within two points, without the adaptive controller being measurably cheaper. The saving came mainly from starting fewer transmissions, which a count of contacts achieves without reading any runtime signal. The evidence supports batching under battery limits, not the adaptivity of this controller. An agent that learned its period from its own backlog and costs improved on the controller in every scenario and was on average within two points of the best fixed period's delivery in each, although where contacts were frequent a random choice did about as well. Whether that holds on real devices, where links fail and contacts end, is the question to answer next.

\section*{Code and Data Availability}

\begin{sloppypar}
The simulator, frozen protocol, scripts and result files are in the \texttt{evaluation\_v2} directory of \url{https://github.com/SanthoshAshish/delta-crdt-mobile-sync}. The data for Table~\ref{tab:mechanism} are in the file \texttt{results/runs.csv} there. The learning agent, its protocol, tuning results and runs are in the \texttt{evaluation\_learning} directory.
\end{sloppypar}

\section*{Use of Generative AI}

A generative AI assistant (Claude, Anthropic) was used to revise and extend the text of this paper; to compute the descriptive analysis in Section~\ref{sec:mechanism}; to design, implement, run and analyse the learning-agent experiment in Section~\ref{sec:learning}; and to prepare the tables, Figures~\ref{fig:forest} and~\ref{fig:curve}, and the \LaTeX{} source. The authors are responsible for all content.

\end{document}